\documentclass[10pt,letterpaper]{article}
\pdftrailerid{}
\usepackage{ijcai27}
\usepackage{times}
\usepackage[utf8]{inputenc}
\usepackage{amsmath,amssymb,graphicx,booktabs,array,url}
\usepackage[small]{caption}
\usepackage{algorithm,algpseudocode}
\algrenewcommand\algorithmicrequire{\textbf{Input:}}
\algrenewcommand\algorithmicensure{\textbf{Output:}}
\algrenewcommand\alglinenumber[1]{\footnotesize #1:}
\usepackage{zi4}
\usepackage[T1,OT1]{fontenc}
\newcommand{\codefont}{\fontencoding{T1}\ttfamily\selectfont}
\usepackage{listings}
\lstdefinestyle{training}{
  language=Python, basicstyle=\small\codefont, keywordstyle=\bfseries,
  commentstyle=\normalfont\small\codefont, columns=fullflexible,
  keepspaces=true, showstringspaces=false, upquote=true,
  frame=lines, framerule=.45pt, framesep=5pt,
  numbers=left, numberstyle=\normalfont\scriptsize, numbersep=9pt,
  xleftmargin=1.7em, framexleftmargin=1.7em, aboveskip=1.0em, belowskip=1.0em}
\usepackage[hidelinks]{hyperref}
\hypersetup{pdftitle={MV-JEPA: A World Model for Planning across Observation Conditions},pdfauthor={Kaibo Xiang and Qingfeng Liu}}
\title{MV-JEPA: A World Model for Planning across Observation Conditions}
\author{Kaibo Xiang \And Qingfeng Liu\thanks{Corresponding author.}
\affiliations
Hosei University
\emails
kaiboxiang9@gmail.com, qliu@hosei.ac.jp}
\begin{document}
\maketitle
\begin{abstract}
Goal-conditioned planning can fail when the current observation and the goal image differ in camera pose or background, even if the world model has encountered both observation conditions during training. We propose the \textbf{Multi-View Joint-Embedding Predictive Architecture (MV-JEPA)}, a latent world model for planning across observation conditions. The key idea is cross-view prediction. Given synchronized views of a trajectory, MV-JEPA makes a single action-conditioned prediction per view at each time step and matches it to the latent representations of the next world state across all views. We show that the resulting prediction loss decomposes exactly into a consensus prediction term and a pairwise alignment term, explaining how cross-view prediction encourages invariance to observation conditions. At planning time, MV-JEPA requires only a single current view and one goal image. Across three simulated environments, mean planning success under mismatched observation conditions is 1.2\% for the original LeWorldModel and 0.6\% for a baseline trained on both views without cross-view prediction. With the same paired training data, MV-JEPA outperforms this baseline under mismatched conditions in all 18 combinations of environment, model capacity and training seed. Its mean success rate reaches 28.6\% under mismatched conditions, close to its 27.4\% under matched conditions.
\end{abstract}
\section{Introduction}
\begin{figure*}[t]\centering
\includegraphics[width=1\linewidth]{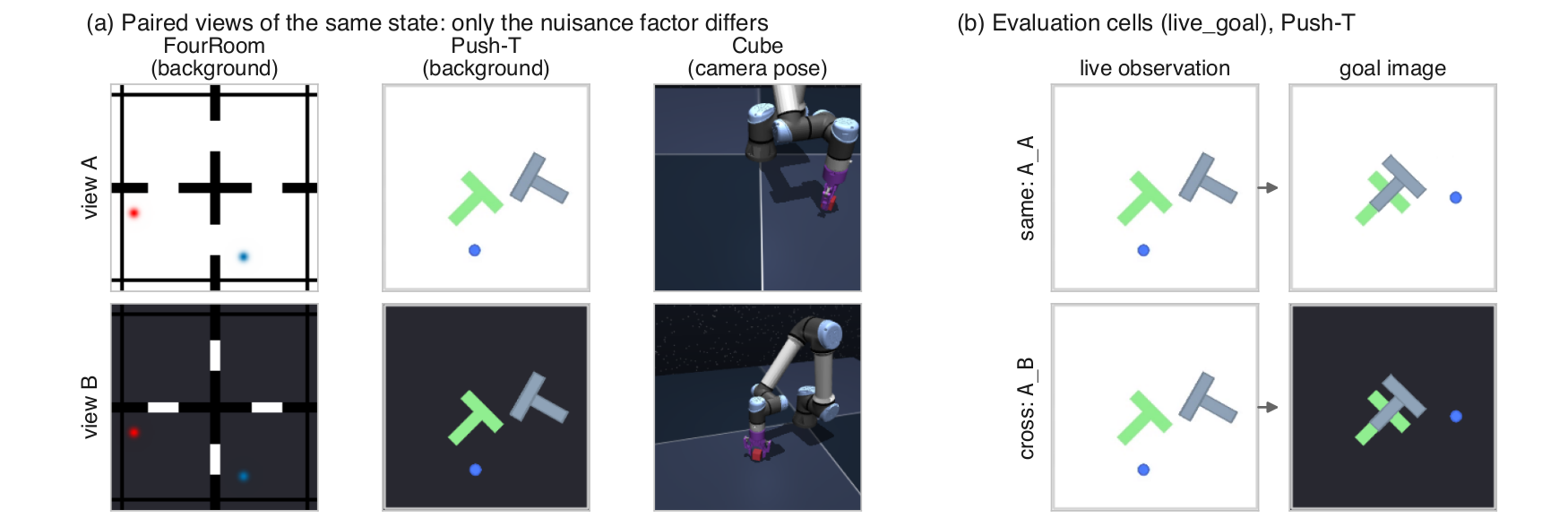}
\caption{Planning across observation conditions. \textbf{(a)} Each column shows two views of the same world state under conditions $A$ (top) and $B$ (bottom). Only the background changes in FourRoom and Push-T, and only the camera pose changes in Cube. \textbf{(b)} Two of the four combinations evaluated in Push-T. The current observation and goal image have matching backgrounds in the top row (\texttt{A\_A}, labeled ``same'') and different backgrounds in the bottom row (\texttt{A\_B}, labeled ``cross''). We arranged the validation frames with AI assistance.}\end{figure*}

World models enable agents to plan their actions by predicting future world states \cite{ha2018,hafner2019,hafner2025,hansen2024}. Joint-Embedding Predictive Architectures (JEPAs) \cite{lecun2022} perform such predictions in latent space. An encoder maps each observation to a latent representation, and a predictor forecasts the next latent representation given past representations and actions. Because pixel reconstruction is unnecessary, the encoder is free to discard information irrelevant to prediction. This approach has progressed from image representation learning \cite{assran2023} and video understanding \cite{bardes2024,assran2025} to robotic control \cite{zhou2024,maes2026b}. In particular, LeWorldModel (LeWM) \cite{maes2026b} jointly trains the encoder and predictor from pixels using only two loss terms. For goal-conditioned planning, the planner searches for an action sequence that minimizes the latent distance between the predicted outcome and the goal.

For this distance to guide planning, it should reflect differences in the underlying \emph{world state}, which includes the task-relevant properties of the agent and its surroundings. As Figure~1(a) illustrates, changes in \emph{observation conditions}, such as the background or camera pose, can produce different \emph{views} of the same world state.

Consider the Push-T task in Figure~1(b). The current observation is identical in both rows, and the agent must push the T-shaped block to the same target pose. Only the background of the goal image changes. A sequence of pushes that succeeds in the top row should also succeed in the bottom row. A shift in the goal representation due to the background, however, can change the ranking of candidate action sequences.

A world model can predict accurately within each view and still fail to plan across views. Training on both views need not resolve this problem. If each prediction is matched only to the next-state representation from its source view, the prediction loss places no direct constraint on the distance between representations of the same world state across views.

To address this limitation, we propose the \textbf{Multi-View Joint-Embedding Predictive Architecture (MV-JEPA)} for goal-conditioned planning under mismatched observation conditions. The key idea is to introduce cross-view prediction into the training of world models. At each time step, MV-JEPA makes a single action-conditioned prediction from each view of a trajectory. We match that prediction to the latent representations of the next world state in all synchronized views, including the view used to make the prediction. Because all these representations must match the same prediction, the loss encourages them to align across observation conditions.

We formalize this intuition by showing that the resulting prediction loss decomposes exactly into a consensus prediction term and a pairwise alignment term with unit weight under our loss normalization (Proposition~1). Gradients through the targets allow the alignment term to shape the encoder directly.

We evaluate planning in the three simulated environments in Figure~1(a). Each start--goal pair yields four cases. In the two matched cases, the current observation and goal image share condition $A$ or $B$. In the mismatched cases, the agent plans from $A$ toward a goal shown under $B$, or vice versa.

We compare MV-JEPA with single-view LeWM and three multi-view controls. Aug uses the same paired views as MV-JEPA but matches predictions only to same-view targets. Aug2x doubles Aug's prediction weight. Align adds an explicit alignment penalty to Aug.

Averaged across configurations, Aug succeeds in 23.4\% of episodes in each matched case. Under mismatched conditions, MV-JEPA raises mean planning success from 0.6\% with Aug to 28.6\%, close to the 27.4\% it achieves under matched conditions.

Our contributions are as follows.

\begin{itemize}
\item We propose MV-JEPA, a world model that enables goal-conditioned planning even when the current observation and the goal image are obtained under different observation conditions. MV-JEPA addresses this problem through cross-view prediction during training.
\item We show that the prediction loss decomposes exactly into a consensus prediction term and a pairwise alignment term, explaining how cross-view prediction encourages invariance to observation conditions without an additional alignment hyperparameter.
\item We demonstrate that, under mismatched observation conditions, MV-JEPA achieves a substantially higher mean planning success rate than both the original LeWM and our multi-view baseline (Aug). This rate is close to that achieved by MV-JEPA under matched conditions.
\end{itemize}
\section{Preliminaries}
\subsection{Goal-Conditioned Planning}
Given a single view $o_t$ of the current world state and a goal image $o_g$, the planner seeks an action sequence that reaches the world state depicted in $o_g$. The two images may share the same observation conditions (\emph{matched}) or differ in camera pose or background (\emph{mismatched}). Changing these conditions leaves the physical task and the criterion for success unchanged.

\subsection{Latent World Models}
LeWM \cite{maes2026b} jointly trains the encoder and predictor. An image encoder maps $o_t$ to $z_t=f_\theta(o_t)\in\mathbb{R}^D$, and an action encoder maps $a_t$ to $u_t=g_\psi(a_t)$. The predictor uses up to $H$ steps of history. With a full history, its next-step prediction is $\hat z_{t+1}=P_\phi(z_{t-H+1:t},u_{t-H+1:t})$. During training, the predictor takes encoded observations as inputs at each step (teacher forcing). Its target is $z_{t+1}=f_\theta(o_{t+1})$ from the same view as the input. We write $\hat z$ and $z_{+}$ for the predictions and their corresponding next-step targets over a training window. The same encoder produces the predictor inputs and the targets, and gradients flow through both.

If the encoder maps every image to the same vector, a predictor that always outputs that vector achieves zero mean-squared error. To discourage this collapse, LeWM uses the Sketched Isotropic Gaussian Regularizer (SIGReg) \cite{balestriero2025}, which encourages the batch of representations $Z$ to follow an isotropic Gaussian distribution. Writing $\|\cdot\|^2$ for the mean squared error over window, time and feature indices, the full loss is $\mathcal L_{\mathrm{LeWM}}=\|\hat z-z_{+}\|^2+\beta\,\mathrm{SIGReg}(Z)$, where $\beta$ weights the regularizer. SIGReg constrains the distribution of representations without specifying which observations depict the same world state.

Starting from the encoded current observation, the planner predicts the outcome of each candidate action sequence by feeding each predicted representation back into the model. The planning cost sums the squared Euclidean distances from the last two predicted representations to the goal representation $z_g=f_\theta(o_g)$. With the model fixed, the planner minimizes this cost by adjusting the actions through backpropagation. It executes the first few actions and replans from the new observation. Under mismatched conditions, every candidate is thus evaluated against a goal encoded from a different view.

\section{Related Work}
World models support both policy learning from imagined trajectories \cite{ha2018,hafner2020,hafner2025} and online planning over candidate action sequences \cite{hafner2019,hansen2022,hansen2024}. For image goals, DINO-WM predicts the evolution of frozen DINOv2 features \cite{zhou2024,oquab2024}, V-JEPA 2-AC learns action-conditioned predictions from video \cite{assran2025}, and LeWM jointly trains its encoder and predictor \cite{maes2026b}. All three use distances between predicted and goal representations to guide action selection. What matters for planning is how these distances rank candidate action sequences \cite{chahe2026}. When the current observation and the goal image differ in observation conditions, this ranking depends on distances across views. A prediction loss that uses targets only from the input view does not directly constrain these distances.

Changes in background and camera pose can impair visual control \cite{stone2021,hansen2021,yuan2023,fei2025,nakura2026}. Task-informed abstractions and Denoised MDPs use rewards to help a world model distinguish task-relevant features from distractors \cite{fu2021,wang2022}. DreamerPro learns prototypes from observations and recurrent states to capture temporal structure without reconstructing images \cite{deng2022}. These methods address which features a world model should retain. Planning across observation conditions also requires comparing states observed under different conditions. For example, a planner that succeeds with either of two familiar backgrounds may still fail when the current observation shows one background and the goal image shows the other.

Multiple views have long provided supervision for visual representation learning \cite{sermanet2018,kuhn2026}, including a video retrieval method also called MV-JEPA \cite{zhao2026}. In world models, the key design choice is how to use the views to learn action-conditioned dynamics.

Multi-View Masked World Models learn representations by reconstructing masked camera views and then learn dynamics on those representations \cite{seo2023}. XVWM conditions prediction on the requested output view, allowing it to generate future frames from different perspectives given the same input and action \cite{sharma2026}. DUET-DINO jointly models side- and wrist-camera dynamics. Its dual-view planner compares predictions with the corresponding goal image for each camera and combines the two costs \cite{nilavadi2026}.

In our setting, the planner has one current view and one goal image. When the views differ, the planner must compare a prediction from one view with a goal encoded from another. MV-JEPA makes a single action-conditioned prediction from each source view without specifying an output view. During training, all synchronized views supply next-state targets for that prediction.

\section{Method}
\begin{figure*}[t]\centering
\includegraphics[width=1\linewidth]{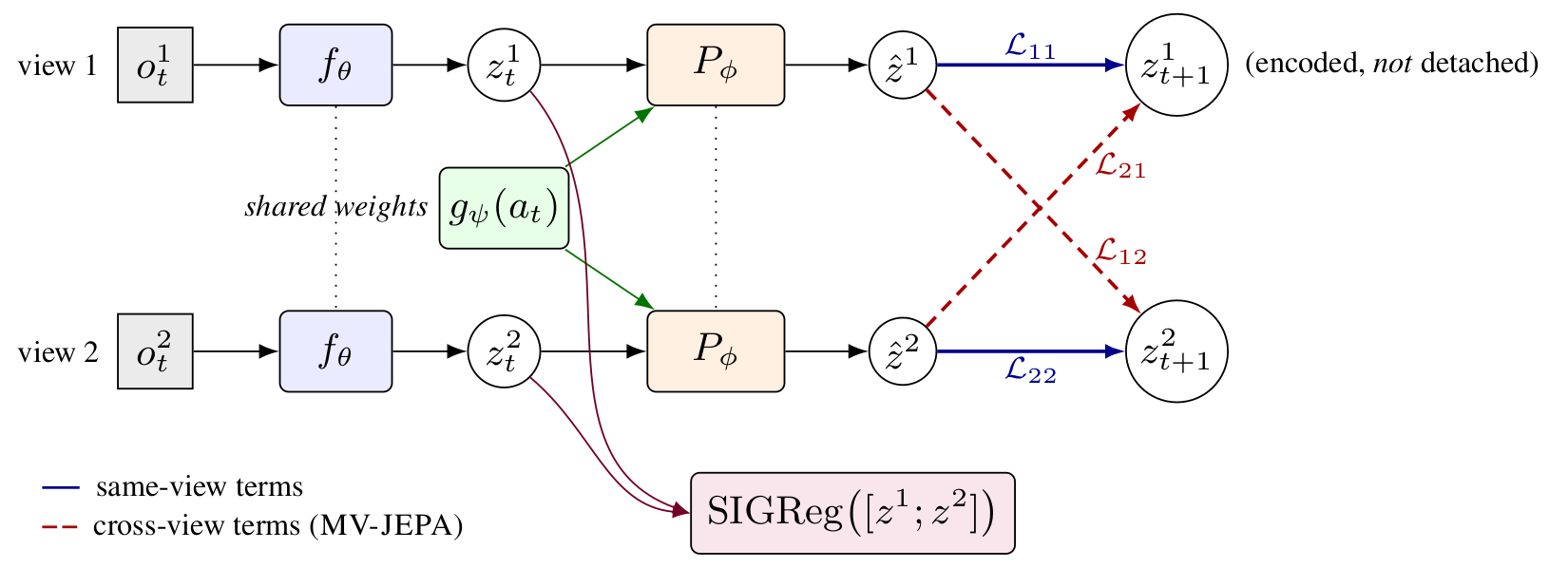}
\caption{Cross-view prediction for $N=2$. Aug uses only same-view targets (solid lines). MV-JEPA adds cross-view targets (dashed lines), giving four errors from two predictions. The encoder and predictor are shared, and gradients flow through both targets.}\end{figure*}

\subsection{Multi-View Prediction}
Figure~2 illustrates the training objective. Each trajectory provides $N$ synchronized views and a single action sequence. At time $t$, the observations $o_t^1,\ldots,o_t^N$ show the same world state under different observation conditions. We render these views in simulation. On real robots, synchronized cameras can provide views from different poses \cite{khazatsky2024}. We sample a minibatch of $M$ trajectory windows, using the same trajectories, start times and ordering for every view. Each window provides $H+1$ frames per view and $H$ action blocks, one per transition. Each block serves as one model action $a_t$.

For view $i$, the shared encoder $f_\theta$ maps each window to a sequence $z^i$ of latent representations. Stacking these sequences gives $Z^i\in\mathbb{R}^{M\times(H+1)\times D}$. The shared action encoder $g_\psi$ produces a single sequence of action embeddings per window. Given the first $H$ encoded frames of view $i$ and the action embeddings, the causal predictor $P_\phi$ produces $H$ next-step predictions $\hat z^i$ in one pass. Causal attention restricts each position $t$ to the history through $t$. We match its prediction to the representations at $t+1$ in every view, including the source view. Let $z_+^j$ denote the last $H$ representations of view $j$. The prediction loss and full training objective are

\begin{equation}
\mathcal{L}_{\mathrm{pred}}^{\mathrm{MV}}
  =\sum_{i=1}^{N}\sum_{j=1}^{N}\big\|\hat z^{i}-z^{j}_{+}\big\|^{2}, 
\end{equation}
\begin{equation}
\mathcal{L}=\mathcal{L}_{\mathrm{pred}}^{\mathrm{MV}}
  +\beta\,\mathrm{SIGReg}\big([Z^{1};\dots;Z^{N}]\big), 
\end{equation}
where $[Z^{1};\dots;Z^{N}]$ concatenates the views along the batch dimension. In Eq.~(1), $\|\cdot\|^2$ denotes the mean squared error over $M$ windows, $H$ prediction steps and $D$ features. We sum these means over all $N^2$ ordered view pairs. Aug keeps only the $N$ same-view terms ($i=j$). MV-JEPA reuses the same predictions for the $N^2-N$ cross-view terms ($i\ne j$).

\begin{algorithm}[H]
\caption{MV-JEPA loss for one minibatch}\label{alg:mv}
\begin{algorithmic}[1]
\Require Views $O^1,\ldots,O^N$, action blocks $\mathbf a$, weight $\beta$
\Ensure Minibatch loss $\mathcal L$
\State $u \gets g_\psi(\mathbf a)$, $\mathcal L_{\mathrm{pred}}^{\mathrm{MV}} \gets 0$
\For{$i=1,\ldots,N$}
    \State $Z^i \gets f_\theta(O^i)$, $z_+^i \gets (Z_t^i)_{t=1}^{H}$
    \State $\hat z^i \gets P_\phi((Z_t^i)_{t=0}^{H-1},u)$
\EndFor
\ForAll{$(i,j)\in\{1,\ldots,N\}^2$}
    \State $\mathcal L_{\mathrm{pred}}^{\mathrm{MV}} \gets \mathcal L_{\mathrm{pred}}^{\mathrm{MV}} + \operatorname{MSE}(\hat z^i,z_+^j)$
\EndFor
\State \Return $\mathcal L_{\mathrm{pred}}^{\mathrm{MV}} + \beta\,\mathrm{SIGReg}([Z^1;\ldots;Z^N])$
\end{algorithmic}
\end{algorithm}
In Algorithm~\ref{alg:mv}, we keep the targets in the computation graph so that gradients reach the encoder through both the inputs and the targets. We backpropagate the total loss and update $\theta$, $\psi$ and $\phi$ jointly with AdamW. Appendix~E gives the tensor shapes and the corresponding training code. We used AI tools to redraw Figure~2 and refine the pseudocode in Algorithm~\ref{alg:mv}.

\subsection{Objective Decomposition}
The following identity shows why matching each prediction to all views encourages alignment across observation conditions.

\textbf{Proposition~1.} Let $\bar z_{+}=\frac{1}{N}\sum_{j}z^{j}_{+}$. Then

\begin{equation}
\begin{aligned}
&\sum_{i=1}^{N}\sum_{j=1}^{N}\big\|\hat z^{i}-z^{j}_{+}\big\|^{2} \\
&= N\sum_{i=1}^{N}\big\|\hat z^{i}-\bar z_{+}\big\|^{2} \\
&\quad +\sum_{j<k}\big\|z^{j}_{+}-z^{k}_{+}\big\|^{2}.
\end{aligned} 
\end{equation}
\emph{Proof.} Write $\hat z^i-z_+^j=(\hat z^i-\bar z_+)+(\bar z_+-z_+^j)$. For fixed $i$, summing the squared errors over $j$ eliminates the cross term because $\sum_j(\bar z_+-z_+^j)=0$. The first term then gives $N\|\hat z^i-\bar z_+\|^2$. The remaining sum is $\sum_j\|z_+^j-\bar z_+\|^2=\frac{1}{N}\sum_{j<k}\|z_+^j-z_+^k\|^2$. Summing over $i$ gives Eq.~(3). This identity holds elementwise and hence for the mean squared error. $\square$

The consensus prediction term draws each prediction toward the mean of the latent representations of the next world state across views. The pairwise alignment term penalizes differences between these representations with a fixed weight of one. Three design consequences follow. (i) The alignment term acts on the encoder only through the targets, so applying a stop-gradient to $z_{+}$ removes its contribution to the encoder update. (ii) Replacing the $N$ targets by their mean while preserving the total prediction weight retains the first term but drops the explicit pairwise penalty. (iii) For $N=2$, the two cross-view terms alone can be minimized without aligning the two targets if the predictor can infer the source view and translate between views. Matching each prediction to both targets yields the pairwise alignment term in Eq.~(3).

For $N=2$, the explicit alignment control (Align, Section~5) instead adds $\lambda\|Z^{1}-Z^{2}\|^{2}$ to Aug. Align retains same-view targets and penalizes differences over all $H+1$ frames. In Eq.~(3), each prediction is drawn toward the mean target with weight $N$, and the alignment term acts on the $H$ target frames with unit weight.

\subsection{Regularization and Computational Cost}
SIGReg operates on $MN$ representations at each of the $H+1$ time positions (Algorithm~1). We apply the same regularization procedure to every multi-view objective.

Both Aug and MV-JEPA run the encoder and predictor once per view per minibatch. The additional cost of MV-JEPA is $N^2-N$ mean-squared errors on tensors already computed by Aug. Single-view LeWM requires only one encoder and predictor pass.

At planning time, we freeze the model and apply the planner from Section~2 to a single current view and a goal image. We optimize candidate sequences with AdamW, execute the first two action blocks of the lowest-cost sequence and replan. This procedure is identical under matched and mismatched conditions (Table~6 in Appendix~A).

\section{Experimental Setup}
\subsection{Environments and Evaluation Protocol}
We use three environments of the \texttt{stable-worldmodel} platform \cite{maes2026a} and their offline training datasets. \textbf{FourRoom} is a navigation task in a four-room layout with a moving distractor. In \textbf{Push-T} \cite{chi2023}, the agent pushes a T-shaped block to a target pose. \textbf{Cube} is a robotic pick-and-place task from OGBench \cite{park2025}. For every episode, we render a second view under condition $B$ from the simulator states recorded under condition $A$. Both views therefore share the same sequence of world states, actions and timestamps. As shown in Figure~1(a), we change only the background in FourRoom and Push-T and only the camera pose in Cube. For a three-view experiment on Cube, we also render a third view under condition $E$, using the original camera pose with reduced diffuse and ambient light.

We use 50 fixed start--goal pairs from held-out episodes per environment. The goal is 60, 75 or 20 steps after the start in FourRoom, Push-T or Cube, respectively. We list the current condition first and the goal condition second. The matched cases are \texttt{A\_A} and \texttt{B\_B}, and the mismatched cases are \texttt{A\_B} and \texttt{B\_A} (Figure~1). A cell consists of the 50 episodes for one model and one ordered condition pair. Our primary endpoint is mean success over the two mismatched cells. We hold task instances, planner settings and planner seed fixed across objectives. Training uses trajectories without goal labels.

\begin{table}[t]\centering
\caption{Objectives in the two-view experiment. Each adds $\beta\,\mathrm{SIGReg}$ to the loss shown. Multi-view objectives pool both views for regularization. Align uses all four frames.}
{\small\setlength{\tabcolsep}{7pt}\begin{tabular}{@{}ll@{}}\toprule
Objective & Loss before regularization\\\midrule
LeWM & $\lVert \hat z^{1}-z^{1}_{+}\rVert^{2}$\\
Aug & $\mathcal{L}_{\mathrm{Aug,pred}}=\sum_i\lVert\hat z^i-z^i_+\rVert^2$\\
Aug2x & $2\mathcal{L}_{\mathrm{Aug,pred}}$\\
Align & $\mathcal{L}_{\mathrm{Aug,pred}} + \lambda\lVert Z^1-Z^2\rVert^2$\\
MV-JEPA & $\sum_{i}\sum_{j}\lVert \hat z^{i}-z^{j}_{+}\rVert^{2}$\\
\bottomrule\end{tabular}}
\end{table}

\subsection{Baselines and Implementation}
For each configuration we fix the architecture, optimizer, schedule, underlying trajectories and number of gradient steps (Table~1). LeWM trains under $A$ only. Aug uses both views but only same-view targets. For $N=2$, Aug2x matches the total prediction weight of MV-JEPA by doubling Aug's prediction loss. Align adds an explicit penalty with $\lambda=0.25$ to Aug. MV-JEPA matches each prediction to targets from both views.

All models follow the LeWM architecture and training recipe. The encoder is a Vision Transformer with patch size 14 on $224\times224$ images, followed by an MLP projector. The predictor is a four-layer causal Transformer with eight heads. Each training window contains four frames spaced five environment steps apart, giving $H=3$ predicted transitions. We train with AdamW (learning rate $5\times10^{-5}$, weight decay $10^{-3}$), bf16 precision and gradient clipping at 1.0, for 10, 9 and 8 epochs on FourRoom, Push-T and Cube. The SIGReg weight $\beta$ is 0.72 for FourRoom and 0.09 for Push-T and Cube, identical across objectives. We use embedding widths of $D=192$ (ViT-Tiny encoder, batch size 128) and $D=384$ (ViT-Small encoder, wider predictor, batch size 64 with two accumulation steps). The two-view experiment covers 90 models (5 objectives, 3 environments, 2 capacities and 3 seeds), yielding 360 cells. Four three-view models add 36 cells, for a total of 19,800 planning episodes (Appendix~D). We used AI-assisted code for model training, evaluation and statistical analysis, and Codex to monitor the experiments.

\subsection{Statistical Analysis}
For each objective, we average the two mismatched cell rates within each environment, capacity and training seed combination. We compare objectives using the $n=18$ paired differences, with equal weight per configuration. We repeat the analysis for matched conditions. Assuming independent sign symmetry of paired differences under the null, we enumerate all $2^{18}$ sign patterns for a two-sided test of the mean difference \cite{edgington2007}. We apply Holm's correction separately to the five comparisons per endpoint \cite{holm1979}. We obtain a percentile confidence interval by resampling the 18 paired differences 10,000 times.

\section{Results}
\begin{table*}[t]\centering
\caption{Planning success (\%) by environment and capacity. For each training seed we average the two cell rates in each panel, then report the mean $\pm$ sample standard deviation across three seeds. Each cell contains 50 episodes. LeWM trains only under condition $A$.}
{\normalsize\setlength{\tabcolsep}{7pt}\begin{tabular}{@{}llrrrrr@{}}\toprule
Environment & Capacity & LeWM & Aug & Aug2x & Align & MV-JEPA\\\midrule
\multicolumn{7}{@{}l}{\textbf{Mismatched conditions} (\texttt{A\_B}, \texttt{B\_A}) --- primary endpoint}\\
FourRoom & $D=192$ & 0.7 $\pm$ 1.2 & 0.0 $\pm$ 0.0 & 0.0 $\pm$ 0.0 & 4.7 $\pm$ 4.5 & \textbf{17.7 $\pm$ 6.1}\\
FourRoom & $D=384$ & 0.0 $\pm$ 0.0 & 0.0 $\pm$ 0.0 & 0.0 $\pm$ 0.0 & 11.3 $\pm$ 1.5 & \textbf{27.0 $\pm$ 6.6}\\
Push-T & $D=192$ & 0.0 $\pm$ 0.0 & 0.7 $\pm$ 0.6 & 0.0 $\pm$ 0.0 & 37.7 $\pm$ 1.5 & \textbf{39.0 $\pm$ 5.6}\\
Push-T & $D=384$ & 0.0 $\pm$ 0.0 & 0.0 $\pm$ 0.0 & 0.0 $\pm$ 0.0 & 45.0 $\pm$ 11.4 & \textbf{59.0 $\pm$ 7.0}\\
Cube & $D=192$ & 5.0 $\pm$ 2.6 & 0.0 $\pm$ 0.0 & 0.3 $\pm$ 0.6 & 3.0 $\pm$ 1.7 & \textbf{1.7 $\pm$ 1.2}\\
Cube & $D=384$ & 1.3 $\pm$ 1.2 & 2.7 $\pm$ 0.6 & 5.0 $\pm$ 2.6 & 25.0 $\pm$ 6.1 & \textbf{27.0 $\pm$ 3.5}\\
\midrule
\multicolumn{7}{@{}l}{\textbf{Matched conditions} (\texttt{A\_A}, \texttt{B\_B})}\\
FourRoom & $D=192$ & 23.3 $\pm$ 5.9 & 12.0 $\pm$ 6.6 & 9.0 $\pm$ 5.6 & 11.7 $\pm$ 3.8 & \textbf{21.3 $\pm$ 4.6}\\
FourRoom & $D=384$ & 19.3 $\pm$ 2.3 & 10.7 $\pm$ 9.6 & 14.0 $\pm$ 5.3 & 31.0 $\pm$ 5.0 & \textbf{25.3 $\pm$ 1.5}\\
Push-T & $D=192$ & 22.7 $\pm$ 3.2 & 49.7 $\pm$ 14.0 & 20.0 $\pm$ 4.0 & 34.0 $\pm$ 1.7 & \textbf{36.7 $\pm$ 8.4}\\
Push-T & $D=384$ & 22.0 $\pm$ 1.7 & 51.3 $\pm$ 3.1 & 34.0 $\pm$ 1.0 & 47.7 $\pm$ 1.2 & \textbf{54.0 $\pm$ 5.3}\\
Cube & $D=192$ & 19.0 $\pm$ 3.6 & 1.0 $\pm$ 1.0 & 0.0 $\pm$ 0.0 & 2.0 $\pm$ 2.0 & \textbf{2.0 $\pm$ 1.7}\\
Cube & $D=384$ & 12.0 $\pm$ 2.0 & 16.0 $\pm$ 4.4 & 15.3 $\pm$ 3.1 & 26.3 $\pm$ 6.7 & \textbf{25.3 $\pm$ 3.8}\\
\bottomrule\end{tabular}}
\end{table*}

\begin{table}[t]\centering
\caption{Paired differences across 18 configurations. $\Delta$ is the mean gain in percentage points (pp). Wins count strictly positive differences. We report exact two-sided sign-flip $p$-values and Holm-adjusted values for each panel.}
{\small\setlength{\tabcolsep}{3pt}\begin{tabular}{@{}lrrrr@{}}\toprule
Comparison & $\Delta$ (pp) & Wins & $p$ & $p_{\mathrm{Holm}}$\\\midrule
\multicolumn{5}{@{}l}{\textbf{(a) Mismatched conditions (primary endpoint)}}\\
MV-JEPA $\!-\!$ Aug & +28.00 & 18/18 & $<\!10^{-4}$ & $<\!10^{-4}$\\
MV-JEPA $\!-\!$ Aug2x & +27.67 & 18/18 & $<\!10^{-4}$ & $<\!10^{-4}$\\
MV-JEPA $\!-\!$ Align & +7.44 & 14/18 & 0.0058 & 0.012\\
MV-JEPA $\!-\!$ LeWM & +27.39 & 15/18 & $<\!10^{-4}$ & 0.0002\\
Aug2x $\!-\!$ Aug & +0.33 & 3/18 & 0.438 & 0.438\\
\midrule
\multicolumn{5}{@{}l}{\textbf{(b) Matched conditions (specificity check)}}\\
MV-JEPA $\!-\!$ Aug & +4.00 & 12/18 & 0.220 & 0.440\\
MV-JEPA $\!-\!$ Aug2x & +12.06 & 17/18 & $<\!10^{-4}$ & $<\!10^{-4}$\\
MV-JEPA $\!-\!$ Align & +2.00 & 10/18 & 0.284 & 0.440\\
MV-JEPA $\!-\!$ LeWM & +7.72 & 13/18 & 0.064 & 0.192\\
Aug2x $\!-\!$ Aug & -8.06 & 3/18 & 0.022 & 0.089\\
\bottomrule\end{tabular}}
\end{table}

\begin{figure*}[t]\centering
\includegraphics[width=.62\linewidth]{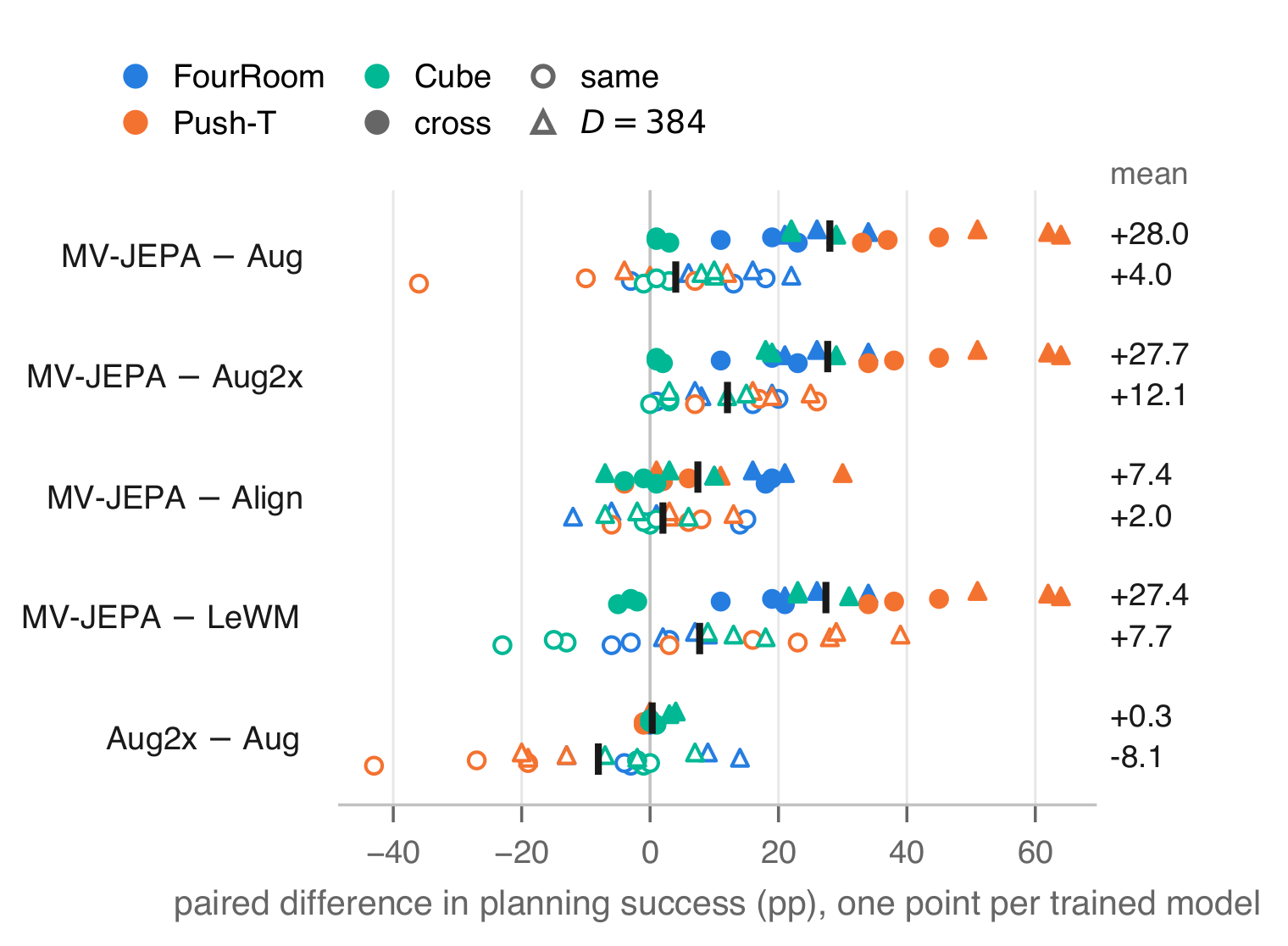}
\caption{Paired differences for each configuration in Table~3. Color indicates the environment and triangles denote $D=384$. Filled markers (``cross'') show differences under mismatched conditions and open markers (``same'') show differences under matched conditions. Black bars and the numbers on the right give the means.}\end{figure*}

We used AI-assisted scripts to produce Tables~2--4 and Figure~3. Table~2 reports planning success by environment and capacity. Table~3 and Figure~3 give the paired comparisons. Our main comparison is between MV-JEPA and Aug. Both train on the same paired observations and make one prediction per view. They differ only in which targets enter the prediction loss.

\subsection{Planning across Observation Conditions}
Under mismatched conditions, MV-JEPA raises mean planning success from 0.6\% with Aug to 28.6\%. MV-JEPA outperforms Aug in all 18 configurations. The mean gain over Aug is 28.00 percentage points (bootstrap 95\% CI $[19.7, 36.5]$ pp). The exact $p$-value reaches the test's lower bound of $7.6\times10^{-6}$ ($p_{\mathrm{Holm}}<10^{-4}$). MV-JEPA also improves over LeWM by 27.39 pp ($p_{\mathrm{Holm}}=0.0002$). The mean gain over Aug is positive in every environment--capacity stratum (Appendix~C).

MV-JEPA achieves 27.4\% mean success when the conditions match, close to its 28.6\% under mismatched conditions. The improvement over Aug is +4.00 pp under matched conditions (12/18 configurations, $p_{\mathrm{Holm}}=0.44$), compared with +28.00 pp under mismatched conditions (Table~3, Figure~3). The paired tests compare MV-JEPA with Aug within each setting. The comparison of the two MV-JEPA rates is descriptive.

\subsection{Ablation Studies}
LeWM succeeds in 38.4\% of episodes when both images are rendered under the training condition (\texttt{A\_A}), in 1.0\% when both are rendered under the unseen condition (\texttt{B\_B}), and in 1.2\% when conditions differ. Under mismatched conditions, success is zero in three of the six environment--capacity strata. For LeWM, each mismatched case involves a condition absent from training.

\begin{table*}[t]\centering
\caption{Three-view Cube experiment (one training seed). Each entry under a current condition gives success (\%) for goals under $A/B/E$, in that order. The last two columns average all nine cells and the four mismatched cells involving $E$, respectively.}
{\normalsize\setlength{\tabcolsep}{6pt}\begin{tabular}{@{}llcccrr@{}}\toprule
Objective & Capacity & Current $A$ & Current $B$ & Current $E$ & All & Mismatched with $E$\\\midrule
Aug & $D=192$ & 0/2/0 & 0/2/0 & 2/2/0 & 0.89 & 1.00\\
MV-JEPA & $D=192$ & 2/0/2 & 8/0/6 & 4/2/2 & 2.89 & 3.50\\
Aug & $D=384$ & 2/4/2 & 0/6/4 & 0/4/4 & 2.89 & 2.50\\
MV-JEPA & $D=384$ & 24/30/18 & 24/30/18 & 24/32/20 & 24.44 & 23.00\\
\bottomrule\end{tabular}}
\end{table*}

Aug sees both views of every frame. It achieves 23.4\% success on both \texttt{A\_A} and \texttt{B\_B}, yet succeeds in only 0.6\% of episodes under mismatched conditions. Aug can plan under either condition in isolation, but its prediction loss never compares a prediction from one view with the next-state target from the other. At a fixed number of gradient steps, training on both views also has a cost. On \texttt{A\_A}, Aug falls below the single-view LeWM (23.4\% versus 38.4\%).

For $N=2$, both Aug and MV-JEPA make two predictions per time step. Aug compares each prediction with one target, giving two loss terms. MV-JEPA compares each with both targets, giving four. Aug2x doubles the weight of each of the two terms in Aug. It changes success under mismatched conditions by only +0.33 pp (3/18 configurations, $p_{\mathrm{Holm}}=0.44$) and lowers success under matched conditions by 8.06 pp ($p=0.022$, $p_{\mathrm{Holm}}=0.089$).

Align reaches 21.1\% mean success under mismatched conditions. MV-JEPA exceeds Align by 7.44 pp (14/18 configurations, $p_{\mathrm{Holm}}=0.012$). The objectives differ in prediction targets, relative weights and which frames enter the alignment term (Section~4). We tested only $\lambda=0.25$, so the advantage over a tuned penalty remains open.

\subsection{Model Capacity}
Under mismatched conditions, MV-JEPA achieves 19.4\% at $D=192$ and 37.7\% at $D=384$. Under matched conditions, it reaches 20.0\% and 34.9\%, compared with 20.9\% and 26.0\% for Aug. These comparisons are descriptive because batch size varies with capacity and affects SIGReg.

On Cube at $D=192$, MV-JEPA achieves only 1.7\% under mismatched and 2.0\% under matched conditions. All multi-view objectives struggle here, whereas LeWM reaches 19.0\% under matched conditions. Increasing the width to $D=384$ brings MV-JEPA to 27.0\% and 25.3\%, respectively. All two-view aggregates include the smaller model.

\subsection{Extension to Three Views}
With three views, MV-JEPA uses nine prediction--target pairs and Aug uses three (Table~4). At $D=384$, MV-JEPA reaches 24.44\% over all nine cells and 23.00\% over the four mismatched cells involving the lighting variant. Aug reaches 2.89\% and 2.50\%, respectively. Both perform poorly at $D=192$. This single-seed result is exploratory.

\section{Discussion and Limitations}
Aug achieves the same mean planning success under each of the two matched conditions (23.4\%). Its low success when the conditions differ (0.6\%) shows why evaluating each condition separately can miss a planning failure. Doubling the prediction loss (Aug2x) yields little improvement, whereas both explicit alignment (Align) and cross-view prediction (MV-JEPA) improve planning under mismatched conditions.

Proposition~1 shows that matching each prediction to all views introduces a penalty on differences between latent representations of the same world state. This provides a mechanism for making predictions and goals comparable across views. What matters for action selection is how the cost ranks candidate sequences. Consider Figure~1(b) again. If changing the goal image's background adds the same constant to every candidate's cost, the ranking remains unchanged. The encoder can therefore retain information about the observation conditions while still supporting planning across them. Some view-specific information may even be useful for control \cite{lee2021,xiao2021,devillers2023}. Our experiments measure planning success directly. They leave open how much information about each condition remains in the learned representations.

MV-JEPA requires synchronized views only during training. A single current view and one goal image suffice for planning. Synchronized cameras can capture different poses on real robots, but collecting pairs that differ only in background is harder outside simulation.

We used only three training seeds per environment--capacity combination in the main experiment. The statistical evidence comes from the pooled comparison across 18 configurations. With three pairs per stratum, the smallest attainable two-sided $p$-value is 0.25. The main comparison between Aug and MV-JEPA uses two observation conditions seen during training. Generalization to a previously unseen camera pose or background remains open. The three-view study uses a single seed. The simulated views share exactly the same world states, actions and timing. Whether approximately synchronized real views suffice remains open. All comparisons are within the LeWM family. Evaluating other world model architectures and alternative training objectives remains future work.

\section{Conclusion}
We introduced MV-JEPA for goal-conditioned planning when the current observation and the goal image differ in camera pose or background. MV-JEPA learns through cross-view prediction. At each time step, it makes one action-conditioned prediction per view and matches it to the next-state representations of all synchronized views. The resulting prediction loss encourages alignment across views. The planner remains unchanged. Across three simulated environments, MV-JEPA raises mean planning success under mismatched conditions from 0.6\% with Aug to 28.6\%, close to its 27.4\% under matched conditions. On Cube, success remains low for the smaller model even when the camera poses match.

Tables 4 and 8 cover all 396 evaluation cells. Appendices A and E detail the settings and loss implementation.

\clearpage
\section*{Acknowledgments}
Qingfeng Liu received financial support from JSPS KAKENHI (JP25K05040) and the Zengin Foundation for Studies on Economics and Finance (grant 2432). We thank NYU IT High Performance Computing for access to the Torch cluster and for technical support.

\section*{Code and Results}
Code, experiment configurations, and per-episode results are available at \url{https://github.com/Qingfeng-Liu/MV-JEPA}.

\section*{Use of AI}
We used OpenAI's ChatGPT and Codex to help write and test code for training, planning, statistical analysis, tables and plots. Codex also helped monitor the experiments. These tools helped us polish the English, clarify the pseudocode, redraw the method diagram and arrange the validation frames in Figures~1 and~4. We reviewed the code and checked the success rates, paired differences and Holm-adjusted $p$-values against the run records.

\onecolumn\pagestyle{plain}
\appendix\setcounter{table}{4}\setcounter{figure}{3}
\section{Implementation Details}
All objectives use the LeWM architecture and training recipe. Tables 5 and 6 were compiled from saved configurations with AI assistance. The objectives differ in the prediction targets, loss weights or alignment penalty (Table~1), and in the number of views used for training.

\textbf{Input preparation.} We scale RGB values to $[0,1]$ and normalize each channel using the ImageNet mean and standard deviation. We standardize each action coordinate using training-set statistics. A model step spans five environment steps. We concatenate the five consecutive actions in temporal order to form a vector of length $5d_a$, where $d_a$ is the action dimension in Table~6.

\textbf{Shared modules.} The action encoder maps each block to 10 features with a one-dimensional convolution of kernel size 1 and then applies a two-layer MLP with hidden width $4D$, a SiLU activation and output width $D$. The predictor conditions each causal Transformer block on the action embeddings through adaptive layer normalization. The image encoder and predictor have separate projection heads, each shared across views. Both heads use a linear layer with 2,048 outputs, batch normalization, GELU and a linear projection to $D$ dimensions. We use the LeWM SIGReg implementation with 1,024 random projections and 17 integration points on $[0,3]$.

\par\noindent\begin{minipage}{\linewidth}\centering
\captionof{table}{Architecture and optimization settings.}
{\small\setlength{\tabcolsep}{3pt}\begin{tabular}{@{}lp{.348\linewidth}p{.348\linewidth}@{}}\toprule
Setting & $D=192$ & $D=384$\\\midrule
Image encoder & ViT-Tiny, patch 14, $224\times224$ input & ViT-Small, patch 14, $224\times224$ input\\
Projector & MLP to $D=192$ & MLP to $D=384$\\
Predictor & causal Transformer, 4 layers, 8 heads, width 192, MLP 1024 & 4 layers, 8 heads, width 384, MLP 2048\\
Parameters (Push-T) & 11.3M & 38.4M\\
Batch size & 128 & 64 with 2 accumulation steps\\
History / frame skip & \multicolumn{2}{l@{}}{3 frames / 5 environment steps}\\
Optimizer & \multicolumn{2}{l@{}}{AdamW, learning rate $5\times10^{-5}$, weight decay $10^{-3}$, gradient clipping 1.0}\\
Precision & \multicolumn{2}{l@{}}{bf16 mixed precision}\\
Predictor dropout & \multicolumn{2}{l@{}}{0.1}\\
Explicit alignment (Align) & \multicolumn{2}{l@{}}{$\lambda=0.25$, anchored on view 1}\\
Loss scale (Aug2x) & \multicolumn{2}{l@{}}{prediction loss $\times 2$, SIGReg unchanged}\\
\bottomrule\end{tabular}}
\end{minipage}\par

\par\medskip
\par\noindent\begin{minipage}{\linewidth}\centering
\captionof{table}{Environment, training and planning settings. Each environment uses the same planner settings across objectives.}
{\small\setlength{\tabcolsep}{4pt}\begin{tabular}{@{}llll@{}}\toprule
Setting & FourRoom & Push-T & Cube\\\midrule
Environment & \texttt{FourRoomDistractors-v0} & \texttt{PushT-v1} & \texttt{OGBCube-v0}\\
Change from condition $A$ to $B$ & background & background & camera pose\\
Action dimension & 2 & 2 & 5\\
Training epochs & 10 & 9 & 8\\
SIGReg weight $\beta$ & 0.72 & 0.09 & 0.09\\
Goal offset (steps) & 60 & 75 & 20\\
Step budget per episode & 210 & 90 & 30\\
Planning horizon (action blocks of 5) & 23 & 15 & 4\\
Receding horizon (blocks executed) & \multicolumn{3}{l@{}}{2}\\
Cost & \multicolumn{3}{l@{}}{squared distance in latent space to the goal representation, last 2 predictions}\\
Optimizer of the planner & \multicolumn{3}{l@{}}{AdamW, 90 iterations}\\
Planner learning rate & 0.1 & 0.05 & 0.05\\
Action sequences optimized in parallel & 200 & 800 & 800\\
Episodes per cell / planner seed & \multicolumn{3}{l@{}}{50 / 42, batch size 1}\\
\bottomrule\end{tabular}}
\end{minipage}\par

\clearpage
\section{Additional Paired Views}
Figure~4 shows four additional world states per environment, each rendered under conditions $A$ (top) and $B$ (bottom). The examples come from validation trajectories. Within a column, only the background (FourRoom, Push-T) or the camera pose (Cube) changes.

\begin{figure}[htbp]\centering
\includegraphics[width=1\linewidth]{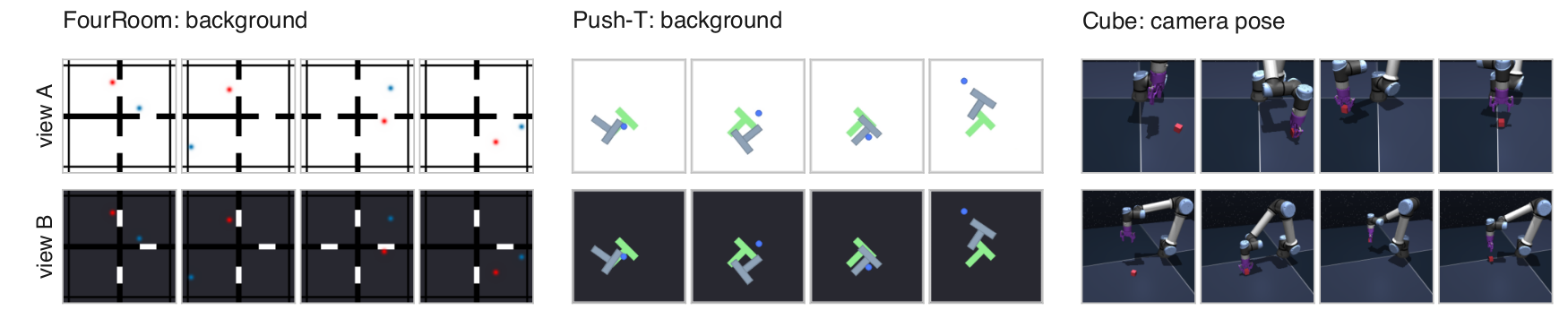}
\caption{Paired views of the same world states under observation conditions $A$ (top row) and $B$ (bottom row). We arranged the validation frames with AI assistance.}\end{figure}

\section{Per-Stratum Tests}
Table~7 compares MV-JEPA with Aug under mismatched conditions. We used AI-assisted code to run the sign-flip tests and tabulate the results. The difference is positive for every seed in each stratum. With three pairs, only $2^3=8$ sign patterns are possible, so the smallest two-sided $p$-value is $2/8=0.250$. The statistical claims in Section~6 concern the pooled comparison across 18 configurations.

\par\noindent\begin{minipage}{\linewidth}\centering
\captionof{table}{MV-JEPA $\!-\!$ Aug under mismatched conditions within each stratum. With $n=3$ training seeds, $p=0.250$ is the floor of the exact test.}
{\normalsize\setlength{\tabcolsep}{9pt}\begin{tabular}{@{}llrrr@{}}\toprule
Env & Capacity & $\Delta$ (pp) & Wins & $p$ (exact)\\\midrule
FourRoom & $D=192$ & +17.67 & 3/3 & 0.250\\
FourRoom & $D=384$ & +27.00 & 3/3 & 0.250\\
Push-T & $D=192$ & +38.33 & 3/3 & 0.250\\
Push-T & $D=384$ & +59.00 & 3/3 & 0.250\\
Cube & $D=192$ & +1.67 & 3/3 & 0.250\\
Cube & $D=384$ & +24.33 & 3/3 & 0.250\\
\bottomrule\end{tabular}}
\end{minipage}\par

\clearpage
\section{Evaluation Counts}
We used an AI-assisted script to compile the two-view success counts in Table~8 ($5\times3\times2\times3\times4=360$ cells). Table~4 reports the complete three-view experiment ($4\times9=36$ cells). Each cell comprises 50 episodes. The totals exclude 16 preliminary evaluations of three-view models restricted to condition pairs drawn from $A$ and $B$.

\par\noindent\begin{minipage}{\linewidth}\centering\captionof{table}{Success counts out of 50 per cell of the main grid. The order is \texttt{A\_A}, \texttt{A\_B}, \texttt{B\_A}, \texttt{B\_B}.}
\small\setlength{\tabcolsep}{3pt}\begin{tabular}{@{}llrccccc@{}}\toprule
Env & Capacity & Seed & LeWM & Aug & Aug2x & Align & MV-JEPA\\\midrule
FourRoom & $D=192$ & 42 & 30/1/1/0 & 4/0/0/7 & 3/0/0/5 & 1/5/0/9 & 12/8/15/12\\
FourRoom & $D=192$ & 43 & 19/0/0/0 & 5/0/0/14 & 1/0/0/14 & 4/6/3/12 & 4/4/7/12\\
FourRoom & $D=192$ & 44 & 21/0/0/0 & 2/0/0/4 & 4/0/0/0 & 1/0/0/8 & 10/10/9/14\\
\addlinespace
FourRoom & $D=384$ & 42 & 22/0/0/0 & 0/0/0/2 & 7/0/0/9 & 23/6/5/13 & 10/14/7/14\\
FourRoom & $D=384$ & 43 & 18/0/0/0 & 9/0/0/12 & 2/0/0/6 & 8/5/8/18 & 14/17/17/13\\
FourRoom & $D=384$ & 44 & 18/0/0/0 & 6/0/0/3 & 9/0/0/9 & 19/5/5/12 & 13/12/14/12\\
\addlinespace
Push-T & $D=192$ & 42 & 24/0/0/0 & 29/1/0/34 & 11/0/0/9 & 15/16/22/18 & 11/16/18/16\\
Push-T & $D=192$ & 43 & 19/0/0/0 & 18/1/0/17 & 6/0/0/10 & 20/18/18/16 & 18/18/20/24\\
Push-T & $D=192$ & 44 & 25/0/0/0 & 25/0/0/26 & 9/0/0/15 & 18/23/16/15 & 21/22/23/20\\
\addlinespace
Push-T & $D=384$ & 42 & 24/0/0/0 & 27/0/0/25 & 18/0/0/15 & 23/28/25/26 & 28/31/33/24\\
Push-T & $D=384$ & 43 & 21/0/0/0 & 26/0/0/22 & 17/0/0/18 & 24/17/15/23 & 32/32/30/28\\
Push-T & $D=384$ & 44 & 21/0/0/0 & 29/0/0/25 & 17/0/0/17 & 27/26/24/20 & 24/24/27/26\\
\addlinespace
Cube & $D=192$ & 42 & 19/1/7/4 & 0/0/0/1 & 0/1/0/0 & 0/1/1/0 & 0/0/3/0\\
Cube & $D=192$ & 43 & 14/0/3/2 & 0/0/0/0 & 0/0/0/0 & 3/3/2/1 & 1/1/0/2\\
Cube & $D=192$ & 44 & 16/1/3/2 & 0/0/0/2 & 0/0/0/0 & 2/1/1/0 & 2/1/0/1\\
\addlinespace
Cube & $D=384$ & 42 & 9/0/0/1 & 13/0/2/5 & 4/2/0/12 & 15/7/14/7 & 19/12/19/9\\
Cube & $D=384$ & 43 & 14/0/2/0 & 11/1/2/8 & 5/3/3/7 & 18/17/15/16 & 15/12/13/12\\
Cube & $D=384$ & 44 & 12/0/2/0 & 7/1/2/4 & 13/2/5/5 & 13/10/12/10 & 15/10/15/6\\
\bottomrule\end{tabular}\end{minipage}\par
\clearpage
\section{Loss Implementation}
\textbf{From Algorithm~1 to the implementation.} Each view $O^i$ has shape $(M,H+1,3,224,224)$, and the shared action blocks $\mathbf a$ have shape $(M,H,5d_a)$. The image encoder applies the same network to each frame and restores the batch and time axes. The prediction $\hat z^i$ and target $z_+^i$ each have shape $(M,H,D)$. For $H=3$, the causal predictor receives frames at environment steps $0,5,10$, and the corresponding targets come from steps $5,10,15$. The three action blocks contain environment actions 0--4, 5--9 and 10--14, respectively. SIGReg uses the full window, including the frame at step 15. Its input shape is $(H+1,MN,D)$, so the batch statistic pools views and trajectories at each time position.

This excerpt of AI-assisted training code shows how to compute all five losses. For MV-JEPA (\texttt{full}), \texttt{\_preds} is the list of predictions, \texttt{\_tgts} contains the full encoded windows, and \texttt{\_sl} is \texttt{slice(1, history\_size + 1)}. Each call to \texttt{F.mse\_loss} compares the same trajectories and time steps in the two tensors. Aug2x and Align use the Aug prediction branch. The former rescales the prediction loss and the latter adds a separate penalty. Logging and other training logic are omitted.

\begin{lstlisting}[style=training]
# ---- prediction loss: N views, N^2 terms for `full` (MV-JEPA) ----
if _vb_mode == "full":
    _preds = [_pc_tf] + [_pred_component(tp, output, level, component)
                         for tp in _teacher_preds_b]
    _tgts  = [tgt_component] + _extra          # NOT detached
    _terms = {}
    for _a, _p in enumerate(_preds):
        for _b, _t in enumerate(_tgts):
            _terms[(_a + 1, _b + 1)] = F.mse_loss(_p, _t[:, _sl])
    teacher_forcing_loss = sum(_terms.values())
else:
    teacher_forcing_loss = F.mse_loss(_pc_tf, tgt_component[:, _sl])
    if _vb_mode == "aug":                      # view i predicts its own future
        for _tp, _t in zip(_teacher_preds_b, _pred_extra):
            teacher_forcing_loss = teacher_forcing_loss + F.mse_loss(
                _pred_component(_tp, output, level, component), _t[:, _sl])

# ---- `aug2x`: the magnitude control, applied to the prediction term only ----
_pls = float(level_cfg.wm.get("pred_loss_scale") or 1.0)
if _pls != 1.0:
    teacher_forcing_loss = teacher_forcing_loss * _pls

# ---- `align`: explicit encoder alignment, anchored on view 1 ----
if _align_on:
    align_loss = sum(F.mse_loss(component_emb, _t) for _t in _extra) / len(_extra)
    component_loss = component_loss + _align_w * align_loss

# ---- SIGReg on the concatenation of all views ----
reg_emb = component_emb
if _extra and (level_cfg.wm.get("cross_view_target") or _vb_mode in ("aug", "full")):
    reg_emb = torch.cat([component_emb] + _extra, dim=0)
sigreg_loss = sigreg(reg_emb.flatten(2).transpose(0, 1))
\end{lstlisting}
\textbf{Implementation checks.} For two views, there are two predictor calls and four mean-squared errors per minibatch. For three views, there are three calls and nine errors. Setting $N=1$ in Algorithm~1 recovers the LeWM loss. The training script also checks the median ratio of prediction loss to the first same-view error over the first ten minibatches. If the individual errors are comparable, the ratio is approximately $N$ for Aug, $2N$ for Aug2x and $N^2$ for MV-JEPA. The ratio alone cannot establish which pairs were used. To check the implementation directly, verify that the prediction loss equals the sum of the $N^2$ individual errors and, with $\beta=0$, that the last frame of each view has a gradient path through its target.

\clearpage
\section{Pairing Audit}
The evaluation configurations specify shared task files, a fixed planner seed and a batch size of one. The saved metrics omit the simulator's internal random seed, so identical hidden randomness across objectives cannot be verified episode by episode. We pair models by environment, capacity and training seed and compare success rates on the shared evaluation suite. The analysis in Section~5 treats the 18 configurations as the units of comparison.

\section{Scope of the Claims}
\begin{itemize}
\item \textbf{Planning across observation conditions.} The main endpoint measures goal-reaching success under mismatched conditions. The decomposition establishes a pairwise alignment penalty in the prediction loss. It gives no guarantee of exact invariance in the learned representations.
\item \textbf{No state-of-the-art claim.} All comparisons are against the published LeWM and against controls constructed within the same family. Augmentation-based and reward-based invariance methods were not evaluated.
\item \textbf{No significance claim for the three-view study}, which uses a single training seed (Table~4).
\item \textbf{Within-stratum comparisons are descriptive.} The minimum two-sided $p$-value is 0.250 (Appendix~C).
\item \textbf{Capacity comparisons are descriptive.} The embedding width was varied jointly with the batch size, and SIGReg is a batch statistic.
\item \textbf{Explicit versus predictive alignment.} Align was evaluated with a single $\lambda$, so the comparison with MV-JEPA does not establish which way of aligning is better at a tuned weight.
\item \textbf{The Cube $D=192$ negative result} is reported in the main text and included in all relevant two-view aggregates.
\end{itemize}

\begin{thebibliography}{}
\bibitem[\protect\citeauthoryear{Assran \bgroup\em et al.\egroup}{2023}]{assran2023}
Mahmoud Assran, Quentin Duval, Ishan Misra, Piotr Bojanowski, Pascal Vincent, Michael Rabbat, Yann LeCun, and Nicolas Ballas. Self-supervised learning from images with a joint-embedding predictive architecture. In \emph{IEEE/CVF Conference on Computer Vision and Pattern Recognition (CVPR)}, 2023. arXiv:2301.08243.

\bibitem[\protect\citeauthoryear{Assran \bgroup\em et al.\egroup}{2025}]{assran2025}
Mahmoud Assran, Adrien Bardes, et al. V-JEPA 2: Self-supervised video models enable understanding, prediction and planning. arXiv:2506.09985, 2025.

\bibitem[\protect\citeauthoryear{Balestriero and LeCun}{2025}]{balestriero2025}
Randall Balestriero and Yann LeCun. LeJEPA: Provable and scalable self-supervised learning without the heuristics. arXiv:2511.08544, 2025.

\bibitem[\protect\citeauthoryear{Bardes \bgroup\em et al.\egroup}{2024}]{bardes2024}
Adrien Bardes, Quentin Garrido, Jean Ponce, Xinlei Chen, Michael Rabbat, Yann LeCun, Mahmoud Assran, and Nicolas Ballas. Revisiting feature prediction for learning visual representations from video. \emph{Transactions on Machine Learning Research}, 2024. arXiv:2404.08471.

\bibitem[\protect\citeauthoryear{Chahe \bgroup\em et al.\egroup}{2026}]{chahe2026}
Amirhosein Chahe, Siwei Cai, and Lifeng Zhou. Latent world models with monotone planning costs for image-goal navigation. arXiv:2608.09073, 2026.

\bibitem[\protect\citeauthoryear{Chi \bgroup\em et al.\egroup}{2023}]{chi2023}
Cheng Chi, Siyuan Feng, Yilun Du, Zhenjia Xu, Eric Cousineau, Benjamin Burchfiel, and Shuran Song. Diffusion policy: Visuomotor policy learning via action diffusion. In \emph{Robotics: Science and Systems (RSS)}, 2023. arXiv:2303.04137.

\bibitem[\protect\citeauthoryear{Deng \bgroup\em et al.\egroup}{2022}]{deng2022}
Fei Deng, Ingook Jang, and Sungjin Ahn. DreamerPro: Reconstruction-free model-based reinforcement learning with prototypical representations. In \emph{International Conference on Machine Learning (ICML)}, 2022.

\bibitem[\protect\citeauthoryear{Devillers and Lefort}{2023}]{devillers2023}
Alexandre Devillers and Mathieu Lefort. EquiMod: An equivariance module to improve self-supervised learning. In \emph{International Conference on Learning Representations (ICLR)}, 2023.

\bibitem[\protect\citeauthoryear{Edgington and Onghena}{2007}]{edgington2007}
Eugene S. Edgington and Patrick Onghena. \emph{Randomization Tests}. Chapman and Hall/CRC, 4th edition, 2007.

\bibitem[\protect\citeauthoryear{Fei \bgroup\em et al.\egroup}{2025}]{fei2025}
Senyu Fei, Siyin Wang, Junhao Shi, et al. LIBERO-Plus: In-depth robustness analysis of vision-language-action models. arXiv:2510.13626, 2025.

\bibitem[\protect\citeauthoryear{Fu \bgroup\em et al.\egroup}{2021}]{fu2021}
Xiang Fu, Ge Yang, Pulkit Agrawal, and Tommi Jaakkola. Learning task informed abstractions. In \emph{International Conference on Machine Learning (ICML)}, 2021.

\bibitem[\protect\citeauthoryear{Ha and Schmidhuber}{2018}]{ha2018}
David Ha and Jürgen Schmidhuber. Recurrent world models facilitate policy evolution. In \emph{Advances in Neural Information Processing Systems (NeurIPS)}, 2018. arXiv:1809.01999.

\bibitem[\protect\citeauthoryear{Hafner \bgroup\em et al.\egroup}{2019}]{hafner2019}
Danijar Hafner, Timothy Lillicrap, Ian Fischer, Ruben Villegas, David Ha, Honglak Lee, and James Davidson. Learning latent dynamics for planning from pixels. In \emph{International Conference on Machine Learning (ICML)}, 2019.

\bibitem[\protect\citeauthoryear{Hafner \bgroup\em et al.\egroup}{2020}]{hafner2020}
Danijar Hafner, Timothy Lillicrap, Jimmy Ba, and Mohammad Norouzi. Dream to control: Learning behaviors by latent imagination. In \emph{International Conference on Learning Representations (ICLR)}, 2020.

\bibitem[\protect\citeauthoryear{Hafner \bgroup\em et al.\egroup}{2025}]{hafner2025}
Danijar Hafner, Jurgis Pasukonis, Jimmy Ba, and Timothy Lillicrap. Mastering diverse control tasks through world models. \emph{Nature}, 640, 2025. arXiv:2301.04104.

\bibitem[\protect\citeauthoryear{Hansen and Wang}{2021}]{hansen2021}
Nicklas Hansen and Xiaolong Wang. Generalization in reinforcement learning by soft data augmentation. In \emph{IEEE International Conference on Robotics and Automation (ICRA)}, 2021.

\bibitem[\protect\citeauthoryear{Hansen \bgroup\em et al.\egroup}{2022}]{hansen2022}
Nicklas Hansen, Xiaolong Wang, and Hao Su. Temporal difference learning for model predictive control. In \emph{International Conference on Machine Learning (ICML)}, 2022.

\bibitem[\protect\citeauthoryear{Hansen \bgroup\em et al.\egroup}{2024}]{hansen2024}
Nicklas Hansen, Hao Su, and Xiaolong Wang. TD-MPC2: Scalable, robust world models for continuous control. In \emph{International Conference on Learning Representations (ICLR)}, 2024. arXiv:2310.16828.

\bibitem[\protect\citeauthoryear{Holm}{1979}]{holm1979}
Sture Holm. A simple sequentially rejective multiple test procedure. \emph{Scandinavian Journal of Statistics}, 6(2):65--70, 1979.

\bibitem[\protect\citeauthoryear{Khazatsky \bgroup\em et al.\egroup}{2024}]{khazatsky2024}
Alexander Khazatsky, Karl Pertsch, et al. DROID: A large-scale in-the-wild robot manipulation dataset. In \emph{Robotics: Science and Systems (RSS)}, 2024.

\bibitem[\protect\citeauthoryear{Kuhn \bgroup\em et al.\egroup}{2026}]{kuhn2026}
Lukas Kuhn, Lucas Maes, Giuseppe Serra, Quentin Le Lidec, Yann LeCun, Randall Balestriero, and Florian Buettner. LeVJEPA: Efficient \& scalable video pretraining without the heuristics. arXiv:2608.27395, 2026.

\bibitem[\protect\citeauthoryear{LeCun}{2022}]{lecun2022}
Yann LeCun. A path towards autonomous machine intelligence. \url{https://openreview.net/forum?id=BZ5a1r-kVsf}, 2022. OpenReview version 0.9.2.

\bibitem[\protect\citeauthoryear{Lee \bgroup\em et al.\egroup}{2021}]{lee2021}
Hankook Lee, Kibok Lee, Kimin Lee, Honglak Lee, and Jinwoo Shin. Improving transferability of representations via augmentation-aware self-supervision. In \emph{Advances in Neural Information Processing Systems (NeurIPS)}, 2021. arXiv:2111.09613.

\bibitem[\protect\citeauthoryear{Maes \bgroup\em et al.\egroup}{2026a}]{maes2026a}
Lucas Maes, Quentin Le Lidec, Luiz Facury, et al. stable-worldmodel: A platform for reproducible world modeling research and evaluation. arXiv:2605.21800, 2026.

\bibitem[\protect\citeauthoryear{Maes \bgroup\em et al.\egroup}{2026b}]{maes2026b}
Lucas Maes, Quentin Le Lidec, Damien Scieur, Yann LeCun, and Randall Balestriero. LeWorldModel: Stable end-to-end joint-embedding predictive architecture from pixels. arXiv:2603.19312, 2026.

\bibitem[\protect\citeauthoryear{Nakura \bgroup\em et al.\egroup}{2026}]{nakura2026}
Mino Nakura, Sriram Krishna, Yufei Wang, Shubham Tulsiani, Zackory Erickson, and David Held. An empirical study on what matters for viewpoint-generalizable policies in visual imitation learning. arXiv:2609.32762, 2026.

\bibitem[\protect\citeauthoryear{Nilavadi \bgroup\em et al.\egroup}{2026}]{nilavadi2026}
Nisarga Nilavadi, Ralf Römer, Moritz Reuss, Michael Krawez, Tobias Jülg, Angela P. Schoellig, Rudolf Lioutikov, and Wolfram Burgard. DUET-DINO: Simultaneous cross-view world modeling for latent planning in robot manipulation. arXiv:2609.10506, 2026.

\bibitem[\protect\citeauthoryear{Oquab \bgroup\em et al.\egroup}{2024}]{oquab2024}
Maxime Oquab, Timothée Darcet, Théo Moutakanni, et al. DINOv2: Learning robust visual features without supervision. \emph{Transactions on Machine Learning Research}, 2024. arXiv:2304.07193.

\bibitem[\protect\citeauthoryear{Park \bgroup\em et al.\egroup}{2025}]{park2025}
Seohong Park, Kevin Frans, Benjamin Eysenbach, and Sergey Levine. OGBench: Benchmarking offline goal-conditioned RL. In \emph{International Conference on Learning Representations (ICLR)}, 2025. arXiv:2410.20092.

\bibitem[\protect\citeauthoryear{Seo \bgroup\em et al.\egroup}{2023}]{seo2023}
Younggyo Seo, Junsu Kim, Stephen James, Kimin Lee, Jinwoo Shin, and Pieter Abbeel. Multi-view masked world models for visual robotic manipulation. In \emph{International Conference on Machine Learning (ICML)}, 2023.

\bibitem[\protect\citeauthoryear{Sermanet \bgroup\em et al.\egroup}{2018}]{sermanet2018}
Pierre Sermanet, Corey Lynch, Yevgen Chebotar, Jasmine Hsu, Eric Jang, Stefan Schaal, and Sergey Levine. Time-contrastive networks: Self-supervised learning from video. In \emph{IEEE International Conference on Robotics and Automation (ICRA)}, 2018.

\bibitem[\protect\citeauthoryear{Sharma \bgroup\em et al.\egroup}{2026}]{sharma2026}
Rishabh Sharma, Gijs Hogervorst, Wayne E. Mackey, David J. Heeger, and Stefano Martiniani. Cross-view world models. arXiv:2602.07277, 2026.

\bibitem[\protect\citeauthoryear{Stone \bgroup\em et al.\egroup}{2021}]{stone2021}
Austin Stone, Oscar Ramirez, Kurt Konolige, and Rico Jonschkowski. The distracting control suite -- a challenging benchmark for reinforcement learning from pixels. arXiv:2101.02722, 2021.

\bibitem[\protect\citeauthoryear{Wang \bgroup\em et al.\egroup}{2022}]{wang2022}
Tongzhou Wang, Simon S. Du, Antonio Torralba, Phillip Isola, Amy Zhang, and Yuandong Tian. Denoised MDPs: Learning world models better than the world itself. In \emph{International Conference on Machine Learning (ICML)}, 2022.

\bibitem[\protect\citeauthoryear{Xiao \bgroup\em et al.\egroup}{2021}]{xiao2021}
Tete Xiao, Xiaolong Wang, Alexei A. Efros, and Trevor Darrell. What should not be contrastive in contrastive learning? In \emph{International Conference on Learning Representations (ICLR)}, 2021.

\bibitem[\protect\citeauthoryear{Yuan \bgroup\em et al.\egroup}{2023}]{yuan2023}
Zhecheng Yuan, Sizhe Yang, Pu Hua, Can Chang, Kaizhe Hu, and Huazhe Xu. RL-ViGen: A reinforcement learning benchmark for visual generalization. In \emph{Advances in Neural Information Processing Systems (NeurIPS), Datasets and Benchmarks Track}, 2023.

\bibitem[\protect\citeauthoryear{Zhao \bgroup\em et al.\egroup}{2026}]{zhao2026}
Yangchen Zhao, Ali Payani, and Caiwen Ding. MV-JEPA: Post-training video encoders for cross-view understanding. arXiv:2611.25172, 2026.

\bibitem[\protect\citeauthoryear{Zhou \bgroup\em et al.\egroup}{2024}]{zhou2024}
Gaoyue Zhou, Hengkai Pan, Yann LeCun, and Lerrel Pinto. DINO-WM: World models on pre-trained visual features enable zero-shot planning. arXiv:2411.04983, 2024.

\end{thebibliography}
\end{document}